\documentclass{article}

\usepackage{PRIMEarxiv}

\usepackage[utf8]{inputenc} % allow utf-8 input
\usepackage[T1]{fontenc}    % use 8-bit T1 fonts
\usepackage{hyperref}       % hyperlinks
\usepackage{url}            % simple URL typesetting
\usepackage{booktabs}       % professional-quality tables
\usepackage{amsfonts}       % blackboard math symbols
\usepackage{nicefrac}       % compact symbols for 1/2, etc.
\usepackage{microtype}      % microtypography
\usepackage{lipsum}
\usepackage{fancyhdr}       % header
\usepackage{graphicx}       % graphics
\usepackage{natbib}       % graphics
\usepackage{amsmath}       % graphics
\graphicspath{{media/}}     % organize your images and other figures under media/ folder
\usepackage{xcolor}
\usepackage{multirow}
\usepackage{array}
\newcolumntype{N}{>{\centering\arraybackslash}p{0.9cm}}
\newcolumntype{C}{>{\raggedright\arraybackslash}m{2.2cm}}

\title{CulTURLU: Learning Turkish Culture, Keeping General Skills
}

\author{
  H. Toprak Kesgin\thanks{Corresponding author.} \\
  Department of Computer Engineering \\
  Yildiz Technical University \\
  Istanbul, Türkiye \\
  \texttt{tkesgin@yildiz.edu.tr} \\
   \And
  M. Fatih Amasyali \\
  Department of Computer Engineering \\
  Yildiz Technical University \\
  Istanbul, Türkiye \\
  \texttt{amasyali@yildiz.edu.tr} \\
}

\begin{document}
\maketitle

\begin{abstract}
Open language models are trained mostly on English text and often give fluent but incorrect answers about the culture of less-represented languages such as Turkish. The goal was to produce small open models with strong knowledge of Turkish culture that keep their general skills. A Turkish culture dataset, CulTURLU-Corpus, was built from Wikipedia, textbooks, news texts and dictionaries, with every example generated from a source text and verified by a separate model or by a program. Gemma models with 1, 2 (effective) and 4 billion parameters were trained on this data mixed with English and general Turkish data, and the weakened skills were recovered with reinforcement learning, distillation from a larger teacher model, and weight merging with the original instruction-tuned model. Accuracy on CulTURLU-Bench, a 1,000-question Turkish culture test, rose from 0.528 to 0.653 for the 4-billion-parameter model, from 0.498 to 0.588 for the 2-billion-effective-parameter model, and from 0.365 to 0.445 for the 1-billion model, while mathematics and instruction following were largely restored. Small open models can thus gain substantial cultural knowledge without training from scratch while largely keeping their general skills. The datasets CulTURLU-Corpus and CulTURLU-Bench are publicly released together with the models (\url{https://huggingface.co/collections/ytu-ce-cosmos/culturlu}).
\end{abstract}

% keywords can be removed

\section{Introduction}
Large language models (LLMs) have fundamentally transformed the way we access information, perform tasks, and solve problems over the past few years. The ability of a single model to demonstrate high performance across a wide range of tasks—such as text generation, question-answering, translation, code generation, and mathematical reasoning—has made these models an essential tool in both research and everyday use. A large number of open-weight models have been released, featuring various architectures and ranging in scale from millions to hundreds of billions of parameters\cite{team2025gemma,touvron2023llama}. These models have demonstrated that even small models with a few billion parameters can successfully perform specific tasks. Studies have shown that training and fine-tuning methods developed on a small scale can be transferred to larger models. Small models are also significant because of their low hardware requirements, their ability to run on local devices, and the fact that they do not require data to leave the organization.

However, the pre-training datasets for LLMs consist primarily of English text. For example, approximately 90\% of the pre-training data for one of the widely used open-weight models is in English; the combined share of the remaining dozens of languages is limited to just a few percent\cite{touvron2023llama}. Due to this imbalance, the models demonstrate the highest performance in English but lag significantly in less-represented languages. It has been shown that multilingual models can solve the same question better when it is translated into English rather than in their own language \cite{etxaniz2024multilingual}. Two main approaches have been followed to address this gap for Turkish. In the first approach, models were trained from scratch using only Turkish text; cosmosGPT \cite{kesgin2024introducing} and Kumru, with 2 and 7 billion parameters \cite{turker2025kumru}, are examples of this approach. However, training from scratch can only be implemented by a limited number of teams due to the high computational cost and the difficulty of finding high-quality Turkish data at this scale. In the second approach, English-dominant or multilingual models were adapted through further training and fine-tuning with Turkish data \cite{acikgoz2024bridging, cosmos2025turkishgemma9bt1, bayar2026building}. A comprehensive evaluation study on Turkish has shown that models fine-tuned specifically for Turkish generally lag behind multilingual general-purpose models, despite being adapted to this language \cite{er2026cetvel}. 

Another limitation is hallucination: the models can generate factually incorrect or fabricated information in a manner so fluent and confident that a user unfamiliar with the subject would not be able to detect it \cite{huang2025survey}. This problem becomes even more pronounced in questions related to languages and cultures that are underrepresented in the training data \cite{trivedi2026so}. Although the models can generate grammatically correct responses in these languages, these answers are often factually incorrect. A multilingual study measuring cultural common knowledge showed that the models perform significantly better when dealing with cultures that are more widely represented online and can provide incomplete or nonsensical answers to questions about underrepresented cultures \cite{myung2024blend}. In other words, models may lack even the most basic knowledge about the culture, history, literature, and everyday life of the relevant language. Since a significant portion of this information is not explicitly written in online sources, simply training the models with more general data does not automatically close this gap.

Turkish exhibits the same limitations. It is an agglutinative language with a rich morphology and accounts for only a small share of the training data of widely used open models. Evaluation datasets developed for Turkish \cite{yuksel2024turkishmmlu, er2026cetvel} demonstrate that translating English tests into Turkish via machine translation leads to the loss of linguistic and cultural nuances, and that models face significant challenges when dealing with topics specific to Turkish culture \cite{yuksel2024turkishmmlu}. However, comprehensive, source-based, and verified training data related to Turkish culture remains limited.

Cultural adaptation can weaken existing skills. Continued pretraining and fine-tuning using target language and cultural data can lead to a decline in the model’s previously acquired abilities \cite{elhady2025emergent, li2024examining}. This phenomenon of catastrophic forgetting manifests itself in abilities such as mathematical reasoning, following instructions, and English proficiency. Therefore, preserving or regaining these abilities while increasing cultural knowledge must be treated as an integral part of the adaptation process.

Three approaches can mitigate this loss. The first is reinforcement learning, which scores the model’s generated answers with a verifiable reward. Group Relative Policy Optimization (GRPO) has become widely used in mathematical reasoning \cite{shao2024deepseekmath, liu2025understanding}. However, the exploitation of vulnerabilities in the reward function by the model (reward hacking) is a known risk of these methods \cite{casper2023open}. The second is on-policy distillation, in which a student model learns from the probabilities of a larger teacher model based on the sequences it generates \cite{agarwal2024policy}. Third are model merging methods that combine the weights of multiple models without requiring training \cite{ilharco2022editing, yadav2023ties}. One such method, “chat vector,” has demonstrated that it is possible to transfer the capabilities of a model trained on one language of an instruction-tuned (chat) model to a model adapted to a new language \cite{huang2024chat}. These methods have generally been studied independently; studies that comparatively address the balance between preserving cultural knowledge and regaining general capabilities across different model scales remain limited.

We investigate these problems for the Turkish language and Turkish culture. First, using real-world sources such as Wikipedia, books, and news articles, we established a data pipeline that generates text based on these sources using Gemini models. In this pipeline, each example is tied to its source text; the examples were verified against the source using a separate judge model. The resulting dataset, CulTURLU-Corpus, consists of raw texts, question–answer pairs, conversational instruction examples, multiple-choice questions, passage-based questions, and test sections kept separate from the training data. We then adapted the Gemma model \cite{team2025gemma} for Turkish across three different scales by blending this dataset with English and Turkish datasets from the literature: Gemma 3 1B, Gemma 4 E2B (approximately 2 billion effective parameters), and Gemma 3 4B. These small scales were chosen deliberately: one goal of this study is to release models that are small enough to run on local hardware yet strong in Turkish, and we therefore compare them with open models of similar size. To mitigate the skill loss caused by cultural training, we compared reward-based reinforcement learning, on-policy distillation  from a larger teacher model, and model merging with an instruction-trained model—as well as their sequential combinations—within the same experimental setup. We measured the models’ knowledge of Turkish culture, their general proficiency in Turkish and English, their performance in mathematics, and their ability to follow instructions.

The contributions of this study are as follows:

CulTURLU-Corpus and CulTURLU-Bench. We present CulTURLU-Corpus, a large Turkish culture dataset, which was generated based on real-world sources and validated using a judge model. The dataset includes separate sections for continued pre-training and instruction fine-tuning. We also release CulTURLU-Bench, a 1,000-question test of Turkish common cultural knowledge. Both are publicly available (Section~\ref{sec:erisim}).

Turkish-adapted open-weight models. We release Gemma models adapted to Turkish culture at three small scales (1B--4B) that can run on local hardware. The models are released as CulTURLU-Gemma3-4B, CulTURLU-Gemma4-E2B, and CulTURLU-Gemma3-1B (Section~\ref{sec:erisim}). While these models demonstrate substantial gains over baseline models in cultural tests (e.g., from 0.528 to 0.653 on the 4B scale), they largely maintain their performance in mathematics and general reasoning.

Comparison of methods to mitigate skill loss. To recover the math and instruction-following skills lost after cultural training, we compare reinforcement learning, on-policy distillation, and Model merging methods within the same experimental setup. We demonstrate that the optimal method combination varies depending on the model scale.

Negative findings and practical lessons. We report that reinforcement learning does not add new knowledge to the model and that minor loopholes in reward design (such as failing to monitor the response language) lead to reward exploitation.

\section{Literature Review}

To adapt models trained on English-dominant corpora to other languages, continued pretraining is commonly applied, followed by fine-tuning. SeaLLMs \cite{nguyen2024seallms}, developed for Southeast Asian languages, were adapted by expanding the vocabulary of an English-dominant base model and performing continued pretraining in the target languages, followed by instruction and alignment training. Elhady et al. \cite{elhady2025emergent} demonstrated that, while removing English from the training mix in this process did not result in a loss of validation performance, it hindered the emergence of capabilities in the target language. This finding suggests that adaptation data should also include examples from the source language. 

Two approaches stand out for Turkish. The first is to train models from scratch using only Turkish text. cosmosGPT \cite{kesgin2024introducing} trained models with 355 million and 774 million parameters, based on the GPT-2 architecture, using only a Turkish corpus; Kumru \cite{turker2025kumru}, on the other hand, trained a model with 7.4 billion parameters from scratch using approximately 300 billion Turkish tokens. The second approach involves adapting existing multilingual models for Turkish. Acikgoz et al. \cite{acikgoz2024bridging} adapted the Mistral-7B and GPT-2-XL models using Turkish data, presenting a new Turkish instruction dataset and a ranking table for Turkish models. Bayar et al. \cite{bayar2026building} adapted the Qwen2.5-7B model for Turkish using continued pre-training, parameter-efficient fine-tuning (LoRA), and model merging. Turkish-Gemma-9b-T1 \cite{cosmos2025turkishgemma9bt1}, on the other hand, trained a Gemma-based model for multi-step reasoning in Turkish. Most of these studies focus on a single model scale and address adaptation in terms of general Turkish language proficiency; incorporating knowledge specific to Turkish culture into the model is not examined as a separate objective.

In recent years, numerous evaluation datasets have been developed to measure the culture-specific knowledge of language models. BLEnD \cite{myung2024blend} assessed everyday cultural knowledge in 13 languages across 16 countries and regions; it demonstrated that models perform significantly better in cultures that are more heavily represented on the internet and that they are better able to answer questions in low-resource languages when the question is posed in English. For Turkish, TurkishMMLU \cite{yuksel2024turkishmmlu} provided approximately 10,000 multiple-choice questions based on the Turkish curriculum and covering culture-specific topics such as Turkish literature and the history of the Republic of Türkiye; it emphasized that machine translation of English tests resulted in the loss of linguistic and cultural nuances. Cetvel \cite{er2026cetvel} measured Turkish language comprehension, production, and cultural proficiency across 23 tasks and, by comparing 33 open models, found that models fine-tuned specifically for Turkish generally lagged behind multilingual general-purpose models.

The vast majority of these evaluation datasets consist of multiple-choice questions or probability comparisons. To measure instruction following, IFEval \cite{zhou2023instruction} proposed programmatically verifiable instructions, such as word limits or the presence of a specific keyword.

Generating instruction data using large models has become widespread with Self-Instruct \cite{wang2023self}. However, the fact that the model relies on its own knowledge in this type of generation increases the risk of hallucinations, particularly in content related to underrepresented cultures \cite{huang2025survey, trivedi2026so}. For this reason, recent studies have focused on grounding the generation in real-world sources. UPDESH \cite{chitale2026updesh} produced a prompt dataset of approximately 9.5 million examples based on language-specific Wikipedia content for 13 Indian languages and guided by a cultural classification; it reported that the greatest gains were observed in languages with low and moderate source availability. The same study also highlighted the limitations of using large models as judge in situations requiring cultural nuance.

Our dataset applies this approach to the Turkish language and Turkish culture, extending source diversity beyond Wikipedia to include books and news articles. Each example is tied to its source text and is verified against the source using a separate judge model. The dataset includes separate sections for continued pre-training, instruction fine-tuning, and evaluation kept separate from training.

It is a well-known issue that training a model with data from a new language or domain can weaken the model’s previous capabilities (catastrophic forgetting). Li and Lee \cite{li2024examining} demonstrated that when they continued to train an aligned model with Traditional Chinese data, the model’s knowledge was preserved but its reliability decreased. Elhady et al. \cite{elhady2025emergent} reported that the ability to learn within context can be lost during the early stages of training in language adaptation. To mitigate this loss, they suggested incorporating source language data into the mix \cite{elhady2025emergent}, using regularization methods that limit changes in key parameters, and repeating samples from the old data during training. Our study applies the first and third of these methods (maintaining English and general Turkish data in the mix, and using repetition data in later stages); nevertheless, it aims to mitigate the remaining loss of ability through post-training methods.

Reinforcement learning with verifiable rewards. Group Relative Policy Optimization (GRPO) \cite{shao2024deepseekmath} is a method that learns by comparing a group of responses generated to the same question without requiring a separate value model, and has become widespread in mathematical reasoning. Tülu 3 \cite{lambert2024tulu} incorporated a reinforcement phase—which rewards only verified answers—into the post-training process for tasks where accuracy can be programmatically verified (mathematics and following precise instructions). Liu et al. \cite{liu2025understanding} demonstrated that dividing rewards by the intra-group standard deviation in GRPO leads to bias in optimization and recommended removing this normalization. Exploitation of vulnerabilities in the reward function by the model is a known risk of these methods \cite{casper2023open}. In our experiments, we also observed that both this normalization and the failure of the reward to check the response language led to exploitation.

The classic approach to training small models from a large teacher involves fine-tuning them on text generated by the teacher. In standard (off-policy) knowledge distillation, a discrepancy arises between the distribution the student observes during training and the distribution it generates on its own. On-policy distillation eliminates this discrepancy by having the student learn from the teacher’s probabilities on the sequences it generates \cite{agarwal2024policy}. MiniLLM \cite{gu2024minillm} uses reverse KL divergence to ensure that the student focuses on the teacher’s dominant modes. These studies generally use distillation to improve task performance; situations where the teacher is weaker than the student in certain areas (in our study, knowledge of Turkish culture) have not been addressed. We investigate this situation by applying distillation only to tasks in which the teacher is strong.

Model merging. Merging weights without requiring training is a cost-effective way to combine the capabilities obtained from different fine-tunings into a single model. Model soups \cite{wortsman2022model} have shown that the weighted average of different fine-tunings of the same model can improve performance. Task arithmetic \cite{ilharco2022editing} defines the difference in weights introduced by fine-tuning as a “task vector”; TIES-Merging \cite{yadav2023ties} and DARE \cite{yu2024language} have proposed trimming and sign election (TIES) and random dropping with rescaling (DARE) to reduce the interference that arises when merging these vectors. Akiba et al. \cite{akiba2025evolutionary} automatically determined the merging scheme using evolutionary search. The most relevant study in terms of language adaptation is the chat vector \cite{huang2024chat}: the weight difference between an instruction-tuned model and the base model can be incorporated into a model adapted to a new language, thereby transferring the instruction-following capability without the need for additional training. Bayar et al. \cite{bayar2026building} also used merging in their Turkish adaptation. These studies primarily measure the effect of merging using multiple-choice or probability-based tests.

Our work differs from prior studies in two respects. First, it provides a large-scale, source-based, verified training and evaluation dataset specific to Turkish culture; existing studies in Turkish focus on general language proficiency, while cultural knowledge is primarily addressed on the assessment side. Second, to address the loss of ability caused by cultural training, it compares reinforcement learning, on-policy distillation, and model merging within the same experimental design and across three different model scales; in the literature, these methods have generally been examined separately and on a single scale.

% =====================================================================
% Yöntem ve Deneyler (Türkçe taslak)
% templateArxiv.tex içinde Literatür Taraması bölümünden sonra
%   \input{yontem_deneyler_tr}
% ile eklenebilir. Gerekli paketler: booktabs, graphicx (şablonda var),
% xcolor ve amsmath (şablona eklenmeli: \usepackage{xcolor,amsmath}).
% Yeni kaynakların BibTeX kayıtları: yontem_deneyler_ek.bib
% (references.bib dosyasının sonuna eklenmeli).
% Kırmızı [ ... ] işaretli yerler: ölçümü süren ya da doğrulanacak değerler.
% =====================================================================

\section{Method}
\label{sec:yontem}

\begin{figure*}[t]
  \centering
  \includegraphics[width=\textwidth]{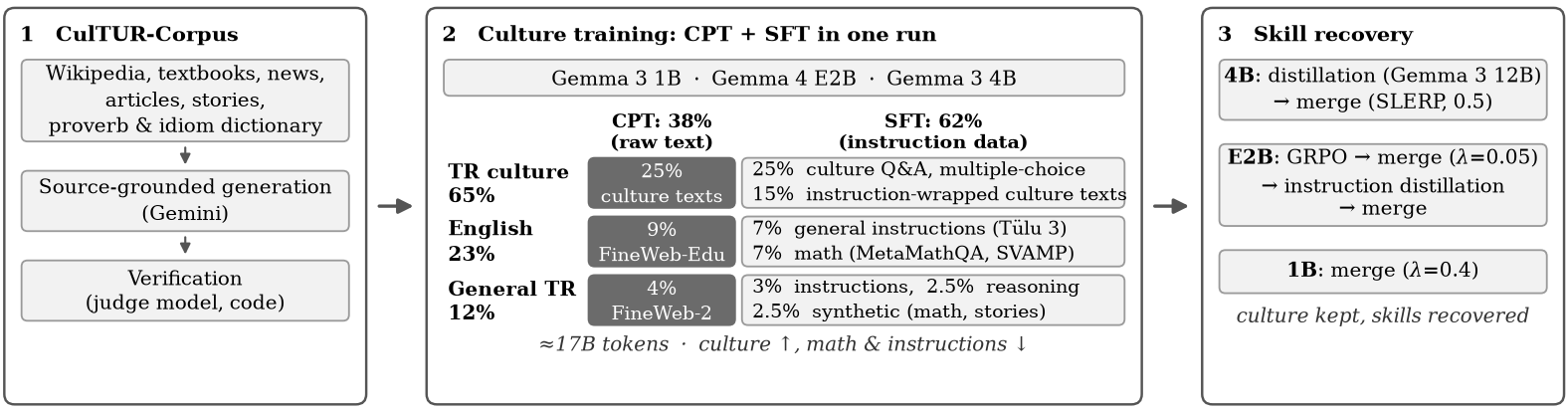}
   \caption{Overview of the pipeline: source-grounded data generation and verification, culture-weighted CPT+SFT, and scale-dependent skill recovery recipes.}
  \label{fig:hat}
\end{figure*}

The study’s methodology consists of a three-stage pipeline (Figure~\ref{fig:hat}). In the first stage, a verified Turkish culture dataset, CulTURLU-Corpus, based on real-world sources is generated. In the second stage, 	off-the-shelf Gemma models are trained in a single long training run—where this dataset is mixed with English and general Turkish data—using both 	continued pretraining (CPT) and instruction fine-tuning (SFT). In the third stage, the mathematics, reasoning, and instruction-following skills that have weakened during cultural training are restored using reinforcement learning, on-policy distillation, and model merging methods, as well as their sequential combinations. The pipeline was applied at three scales: Gemma~3 1B, Gemma~4 E2B (approximately 	2 billion effective parameters), and Gemma~3 4B \cite{team2025gemma, gemmateam2026gemma4}. The 1B and 4B models were trained starting from their instruction-tuned (-it) versions, whereas E2B was trained starting from its pretrained base version.

Table~\ref{tab:aile} compares off-the-shelf open models from several families---Gemma~2 \cite{gemma_2024}, Gemma~3 \cite{team2025gemma}, Gemma~4 \cite{gemmateam2026gemma4}, Llama~3.2 \cite{meta2024llama32}, Qwen2.5 \cite{qwen2.5}, Qwen3 \cite{yang2025qwen3}, Qwen3.5 \cite{qwen3.5}, OLMo~2 \cite{team20252}, Granite~3.3 \cite{ibm2025granite33}, SmolLM2 \cite{allal2025smollm2}, Phi-4-mini \cite{abouelenin2025phi}, Kumru \cite{turker2025kumru}, Turkish-Gemma-9b-v0.1 \cite{cosmos2025turkishgemma9bv01}, and Bilge \cite{bilge2026}---on CulTURLU-Bench, the 1,000-question Turkish culture test (Section~\ref{sec:degerlendirme}), overall and in each of its eight domains (history, music, film and TV, general culture, literature, sports, cuisine, and folklore). Models are grouped by size; Gemma~4 E2B is grouped by its effective parameter count. All off-the-shelf models are instruction-tuned except Bilge-9B, a pretrained base model that was evaluated without a chat template. For reference, the table also includes the final models of this study (CulTURLU-Gemma3-1B, CulTURLU-Gemma4-E2B, and CulTURLU-Gemma3-4B; Section~\ref{sec:ana_sonuclar}). At every scale, Gemma or Gemma-based models achieve the highest accuracy among off-the-shelf models, which makes this family a strong starting point for adaptation. Nevertheless, the most accurate off-the-shelf model at the 1B--4B scale, Gemma~3 4B, answers only 53\% of the questions correctly, and even the most accurate model at 9--12B, Turkish-Gemma-9b-v0.1, answers 72\%, showing that a substantial gap in Turkish cultural knowledge remains.

\begin{table}[t]
  \caption{CulTURLU-Bench accuracy (5-shot), overall and by domain. In each 1B--4B group, the first row is our final model. Bold: Gemma and Gemma-based models; underlined: highest value in each column within a size group; $^\dagger$pretrained base model.}
  \label{tab:aile}
  \centering
  \footnotesize
  \setlength{\tabcolsep}{4pt}
  \begin{tabular}{lr|rrrrrrrr}
    \toprule
    Model & All & Hist. & Music & Film/TV & Gen. & Lit. & Sports & Cuis. & Folk. \\
    \midrule
    \multicolumn{10}{l}{\textit{0.5--1B}} \\
    \textbf{CulTURLU-Gemma3-1B} & \underline{0.445} & \underline{0.550} & \underline{0.344} & 0.383 & \underline{0.544} & \underline{0.408} & \underline{0.395} & \underline{0.500} & \underline{0.471} \\
    \textbf{Gemma~3 1B} & 0.365 & 0.424 & 0.227 & \underline{0.390} & 0.477 & 0.246 & 0.364 & 0.439 & 0.392 \\
    Llama~3.2 1B & 0.346 & 0.371 & 0.240 & \underline{0.390} & 0.389 & 0.292 & 0.341 & 0.415 & 0.373 \\
    Qwen3.5 0.8B & 0.346 & 0.437 & 0.286 & 0.344 & 0.376 & 0.300 & 0.318 & 0.378 & 0.314 \\
    Qwen2.5 0.5B & 0.323 & 0.371 & 0.266 & 0.312 & 0.356 & 0.277 & 0.310 & 0.354 & 0.392 \\
    OLMo~2 1B & 0.286 & 0.305 & 0.331 & 0.214 & 0.309 & 0.308 & 0.287 & 0.232 & 0.275 \\
    \midrule
    \multicolumn{10}{l}{\textit{1.5--2.6B}} \\
    \textbf{CulTURLU-Gemma4-E2B} & \underline{0.588} & \underline{0.623} & \underline{0.552} & \underline{0.442} & \underline{0.758} & \underline{0.585} & \underline{0.550} & 0.561 & \underline{0.686} \\
    \textbf{Gemma~4 E2B} & 0.497 & 0.596 & 0.318 & 0.403 & 0.584 & 0.538 & 0.481 & \underline{0.622} & 0.510 \\
    \textbf{Gemma~2 2B} & 0.428 & 0.490 & 0.286 & 0.370 & 0.570 & 0.377 & 0.434 & 0.488 & 0.451 \\
    Qwen3 1.7B & 0.376 & 0.424 & 0.318 & 0.351 & 0.517 & 0.315 & 0.372 & 0.317 & 0.333 \\
    Qwen2.5 1.5B & 0.375 & 0.384 & 0.318 & 0.364 & 0.483 & 0.254 & 0.388 & 0.451 & 0.392 \\
    Granite~3.3 2B & 0.344 & 0.384 & 0.305 & 0.292 & 0.376 & 0.315 & 0.341 & 0.402 & 0.392 \\
    SmolLM2 1.7B & 0.312 & 0.252 & 0.305 & 0.338 & 0.389 & 0.315 & 0.256 & 0.305 & 0.353 \\
    Kumru-2B & 0.243 & 0.185 & 0.195 & 0.253 & 0.302 & 0.285 & 0.217 & 0.232 & 0.333 \\
    \midrule
    \multicolumn{10}{l}{\textit{3--4B}} \\
    \textbf{CulTURLU-Gemma3-4B} & \underline{0.653} & \underline{0.695} & \underline{0.532} & \underline{0.539} & \underline{0.785} & \underline{0.723} & \underline{0.597} & \underline{0.720} & \underline{0.706} \\
    \textbf{Gemma~3 4B} & 0.528 & 0.623 & 0.416 & 0.455 & 0.597 & 0.492 & 0.504 & 0.659 & 0.549 \\
    Qwen3 4B & 0.462 & 0.523 & 0.338 & 0.422 & 0.638 & 0.400 & 0.450 & 0.427 & 0.510 \\
    Llama~3.2 3B & 0.441 & 0.536 & 0.344 & 0.351 & 0.550 & 0.423 & 0.388 & 0.463 & 0.549 \\
    Qwen2.5 3B & 0.423 & 0.470 & 0.305 & 0.383 & 0.557 & 0.408 & 0.372 & 0.476 & 0.451 \\
    Phi-4-mini & 0.406 & 0.424 & 0.299 & 0.351 & 0.564 & 0.431 & 0.349 & 0.378 & 0.510 \\
    \midrule
    \multicolumn{10}{l}{\textit{9--12B}} \\
    \textbf{Turkish-Gemma-9b-v0.1} & \underline{0.724} & \underline{0.868} & \underline{0.610} & 0.558 & \underline{0.852} & 0.700 & \underline{0.682} & 0.817 & \underline{0.784} \\
    Gemma~3 12B & 0.685 & 0.815 & 0.461 & \underline{0.617} & 0.805 & 0.692 & 0.605 & \underline{0.829} & \underline{0.784} \\
    Bilge-9B$^\dagger$ & 0.669 & 0.815 & 0.506 & 0.519 & 0.758 & \underline{0.754} & 0.581 & 0.780 & 0.745 \\
    Gemma~2 9B & 0.606 & 0.742 & 0.442 & 0.455 & 0.758 & 0.562 & 0.605 & 0.707 & 0.667 \\
    \bottomrule
  \end{tabular}
\end{table}

\subsection{CulTURLU-Corpus}
\label{sec:tkv}

The dataset targets information that is widely known in everyday life in Türkiye but that language models often do not know or misunderstand, along with its source. For this reason, two principles were followed during its creation: (i) each example is based on an actual source text, and the generative model does not add any information beyond this text; (ii) each example is verified either by a separate judge model or by a program.

Articles on Turkish culture on Wikipedia were collected through two complementary channels. In the category-based channel, starting with seed categories related to Turkish culture, the category tree was traversed with breadth-first search. Candidate articles were first pre-scored based solely on summary information; for those that passed the threshold, the full text, the number of page views in the last 90 days, the number of internal links to the article, and the number of corresponding articles in other language versions were collected. The articles were then ranked by a weighted score that combines the WikiProject importance tier with the logarithms of page views, internal links, interlanguage links, and summary length; the logarithmic terms prevent a few very popular articles from dominating the ranking. In the popularity-based channel, to capture topics that do not fit into the category tree but are well-known to the public (TV series, brands, everyday concepts), the monthly “most-viewed pages” lists from the Turkish Wikipedia over the past 24 months have been combined and ranked by total views.

The articles are categorized into the following areas: history, literature, music, film and theater, sports, cuisine, folk culture, geography and places, art and architecture, science and philosophy, general culture, and everyday life. The category for biographical articles is determined based on the primary occupation listed in Wikidata.

The following additional sources were used for underrepresented fields on Wikipedia (particularly cuisine, folk culture, and language): university and school textbooks; texts from the national news agency containing event-independent and timeless information; the Turkish Language Association’s (TDK) Dictionary of Proverbs and Idioms; and jokes and fairy tales from Wikisource. In addition, various other web sources were used, such as academic articles, forum posts, exam-preparation notes, song lyrics, and film information (Table~\ref{tab:tkv_kaynak}). News articles have been categorized by topic into training and test datasets, while books have been divided into blocks, with some blocks reserved exclusively for testing. The books and news articles themselves are not published in the dataset; only examples generated based on them are included.

\begin{figure*}[t]
  \centering
  \includegraphics[width=\textwidth]{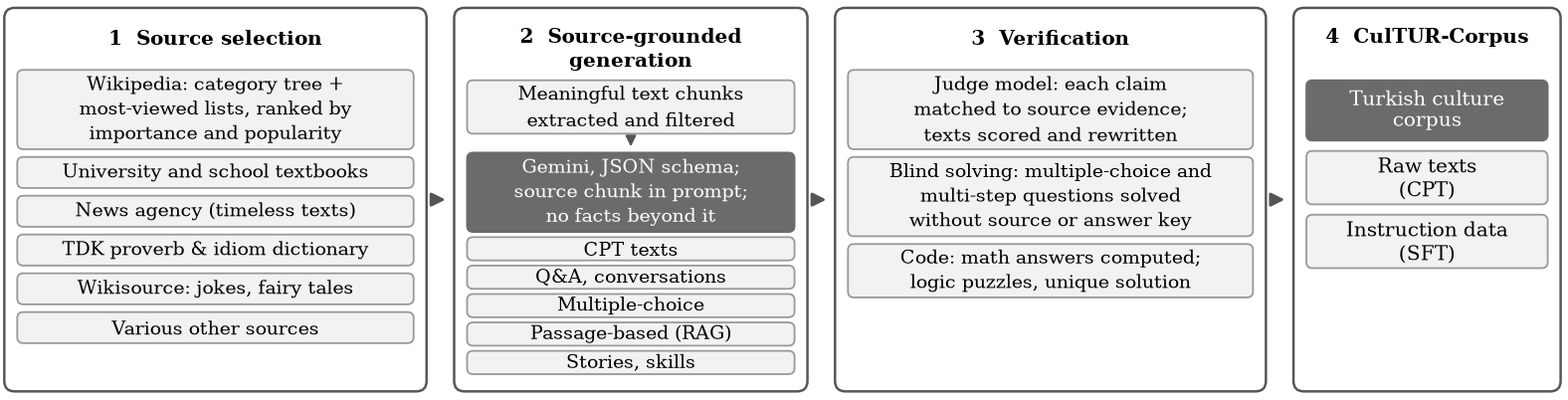}
  \caption{Construction of CulTURLU-Corpus: source selection, source-grounded generation, and type-specific verification.}
  \label{fig:tkv_hat}
\end{figure*}

The examples were generated using Gemini models (primarily Gemini 3.8 Flash; in the initial versions, Gemini 3.5 Flash and Gemini 3.1 Pro) in an output format constrained by a JSON schema. Meaningful text chunks were extracted from each source and filtered; each chunk was provided to the generative model, and the model was instructed not to add any dates, numbers, names, or events not present in the chunk. We generated six types of examples (the full process is summarized in Figure~\ref{fig:tkv_hat}):
\begin{itemize}
  \item \textbf{Raw and rewritten text (CPT):} factual information texts, encyclopedic texts, textbook summaries, explanations of proverbs and idioms, and compilations of local news.
  \item \textbf{Question-answer and conversation examples (SFT):} factual questions; reverse questions (such as “Who is the author of A?” and “Which work was written by B?” together); questions with false premises (to prevent the model from making up answers); questions distinguishing similar entities; multi-step questions linking two entities; more than one correct answer format for the same question.
  \item \textbf{Four-choice questions:} with a brief line of reasoning and justification.
  \item \textbf{Passage-based (RAG) questions:} single-passage, multi-step, comparative, numerical, and questions where the answer is not found in the passage.
  \item \textbf{Short stories with cultural elements:} including stories in which a proverb or idiom is used in accordance with its dictionary definition.
  \item \textbf{Skill section:} Turkish verbal math problems, computer-generated logic puzzles, Turkish spelling correction, and text tasks (summarizing, transforming, and extracting information).
\end{itemize}

Verification was conducted in three ways, depending on the type of example. First, with a judge model: in examples sourced from books and news articles, each claim was matched with a piece of evidence from the source text and verified at the claim level; in factual information texts, a separate verifier scored each text, and low-scoring texts were rewritten based on feedback. Second, by blind solving: multiple-choice and multi-step questions were solved by a separate model without seeing the source text or answer key; only questions solved correctly and having a single correct answer were retained. Third, programmatically: the answers to math problems were checked by computation, and logic puzzles were generated via code with a verified single solution. Finally, 100 examples from each subset were verified using Gemini 3.1 Pro along with the full source text. The error rate in source-based new generation was found to be 0--1\%.

\begin{table*}[t]
  \caption{Sources of CulTURLU-Corpus and the data generated from each.}
  \label{tab:tkv_kaynak}
  \centering
  \small
  \begin{tabular}{p{0.24\textwidth}p{0.36\textwidth}p{0.32\textwidth}}
    \toprule
    Source & Content & Generated data \\
    \midrule
    Wikipedia & Articles on Turkish culture (category- and popularity-based) & CPT texts, Q\&A, conversations, multiple-choice, passage-based questions \\
    University and school textbooks & Text blocks & CPT summaries, Q\&A, multiple-choice, stories \\
    National news agency & Event-independent, timeless texts & CPT texts, Q\&A, multiple-choice \\
    TDK Dictionary of Proverbs and Idioms & Proverbs and idioms with definitions & Explanations, example sentences, stories \\
    Wikisource & Jokes and fairy tales & CPT texts, Q\&A \\
    Various other sources & Academic articles, forum posts, exam-preparation notes, song lyrics, film information & CPT texts, Q\&A, conversations \\
    Synthetic and code-generated & -- & Verbal math, logic puzzles, spelling correction, text tasks \\
    \bottomrule
  \end{tabular}
\end{table*}

\subsection{Culture-Weighted Continued Pretraining and Fine-Tuning (CPT+SFT)}
\label{sec:cptsft}

The 4B and E2B models were trained using a single long training run in which CPT and SFT data were sampled at fixed ratios within the same run. The mixture consists of ten buckets. Culture buckets make up 65\% of the mixture: raw culture text (25\%), culture Q\&As and multiple-choice questions (25\%), and the same raw text wrapped in instructions (15\%). The remaining portion is allocated to English (23\%) and general Turkish (12\%) data to limit the forgetting of general abilities during culture training; retaining the source language in the mixture is consistent with prior findings \cite{elhady2025emergent}. For the English datasets, FineWeb-Edu \cite{penedo2024fineweb}, a Tülu~3 SFT blend \cite{lambert2024tulu}, and verbal math data (MetaMathQA \cite{yu2024metamath} and SVAMP \cite{patel2021svamp}) were used; in the Turkish buckets, the Turkish section of FineWeb-2 \cite{penedo2025fineweb2}, general Turkish instruction data, Turkish reasoning data, and synthetic Turkish data were used.

Training settings: maximum learning rate $5\times10^{-5}$, cosine schedule (minimum rate is 10\% of the maximum rate), 3\% warm-up, weight decay 0.01, Adam $\beta_2=0.95$, gradient clipping 1.0, 500,000 tokens per step, and 34,615 steps (approximately 17 billion tokens). Training was performed on 4 H100 GPUs using DeepSpeed ZeRO-2, with bf16 computation and fp32 AdamW optimizer states; the trained model was not quantized at any stage. The 1B model was trained earlier with the same culture-weighted CPT+SFT approach, followed by GRPO on mathematics and a final SFT stage on CulTURLU-Corpus (2 epochs, peak learning rate $2\times10^{-5}$); the resulting model is referred to as the 1B CPT+SFT model. 

\subsection{Skill Recovery}
\label{sec:geri_kazanim}

For the reinforcement learning step we use GRPO \cite{shao2024deepseekmath}. For each prompt $q$, the model generates $G=8$ responses, and the advantage of each response is computed relative to the group mean:
\begin{equation}
A_i = r_i - \frac{1}{G}\sum_{j=1}^{G} r_j .
\end{equation}
Following prior work \cite{liu2025understanding}, rewards are not divided by the within-group standard deviation; in groups where all responses are wrong, this division turns negligible reward differences into full-magnitude gradients (Section~\ref{sec:odul_istismari}).

The reward combines format, correctness, and fluency components:
\begin{equation}
r = g_{\text{lang}}\cdot f\cdot\left(1 + 2c + c\,p\right),
\label{eq:odul}
\end{equation}
where $f\in\{0,1\}$ indicates compliance with the requested format, $c\in\{0,1\}$ indicates correctness, $p\in[0,1]$ is the fluency score, and $g_{\text{lang}}\in\{0,1\}$ is the language gate. The fluency score is computed only among correct responses, over words not copied from the question, based on the perplexity of a reference model. The language gate sets the reward to zero if the response to a Turkish prompt is not in Turkish or contains a noticeable proportion of characters from a foreign script.

The rewarded tasks are multiple-choice culture questions, open-ended culture questions, and Turkish and English math word problems. Each question is posed with different format instructions, so that instruction following also becomes part of the reward. Math questions are taken only from the training split of the Turkish translation of GSM8K \cite{cobbe2021gsm8k}.

GRPO produces a learning signal only when some of the eight responses are correct and some are wrong; therefore, for each starting model, we selected questions that the model sometimes answers correctly and sometimes does not. To prevent forgetting, a small number of SFT steps on general chat data were interleaved with the rewarded steps.

We also use on-policy distillation \cite{agarwal2024policy}, in which the student generates the response itself, and a frozen teacher model scores the same sequence. The per-token advantage is the difference between the log-probabilities of the teacher and the student:
\begin{equation}
A_t = \operatorname{clip}\!\left(\log \pi_{\text{T}}(y_t\mid y_{<t},q) - \log \pi_\theta(y_t\mid y_{<t},q),\ -8,\ 8\right).
\end{equation}
The expected value of this advantage corresponds to the gradient of the reverse KL divergence on the sequences generated by the student \cite{gu2024minillm}. Pure distillation does not penalize repetition loops; therefore, in some runs the sequence-level reward advantage (Eq.~\ref{eq:odul}) was added to the token-level advantage.

The teacher is not stronger than the student on every task. On an internal 1,000-question development set used for intermediate decisions, the Gemma~3 12B and Gemma~4 31B instruction models score below the 4B student (0.752 and 0.798 vs.\ 0.906). To prevent the student’s cultural knowledge from being pulled toward the teacher’s distribution, distillation was applied only to tasks where the teacher was reliable: mathematics in 4B (teachers Gemma~3 12B and Gemma~4 31B) and following instructions in the final stage of E2B (teacher Gemma~4 E2B instruction model). In the instruction phase of E2B, responses were also scored using a reward that programmatically verified the instruction conditions.

As the third recovery method, the trained model $\theta_{\text{ours}}$ and the off-the-shelf instruction-tuned model of the same scale $\theta_{\text{it}}$ were merged linearly without any training \cite{wortsman2022model}:
\begin{equation}
\theta = (1-\lambda)\,\theta_{\text{ours}} + \lambda\,\theta_{\text{it}} .
\end{equation}
In addition to linear merging, 14 methods and 143 configurations were explored, including spherical interpolation, task arithmetic \cite{ilharco2022editing}, TIES \cite{yadav2023ties}, DARE \cite{yu2024language}, chat vector \cite{huang2024chat}, and layer-wise mixtures. Linear merging and spherical interpolation (SLERP) gave the most consistent results, using uniform merging ratios across layers. The instruction share was chosen per scale: 0.5 with SLERP for 4B, $\lambda=0.4$ for 1B, and $\lambda=0.05$ for E2B (in E2B, higher shares rapidly reduced cultural knowledge).

A different combination yielded the best results at each scale. In 4B, the CPT+SFT model was first trained with pure on-policy distillation from Gemma~3 12B on mathematics prompts (19 rounds), and then merged with gemma-3-4b-it by SLERP with an instruction share of 0.5. In E2B, after combining GRPO (200 rounds) with gemma-4-E2B-it at a $\lambda=0.05$ ratio, distillation + checker reward (20 rounds) was applied to instruction prompts, and the result was merged with the previous step on a 50-50 basis. In 1B, the CPT+SFT model was combined only with gemma-3-1b-it at a $\lambda=0.4$ ratio; at this scale, neither GRPO nor on-policy distillation provided measurable gains over merging alone, which we attribute to the limited capacity of the 1B model. Selection among candidates followed a fixed procedure. A candidate first had to preserve cultural knowledge: no more than 0.015 below the CPT+SFT model on the development set, and equal to or above it on CulTURLU-Bench. Among the candidates meeting this condition, those with the highest sum of GSM8K and GSM8K-TR scores were evaluated on all benchmarks in Table~\ref{tab:ana}. The candidate that scored higher on most of the eight general benchmarks in pairwise comparison was selected, provided that its culture score stayed within one standard error (0.015); when all differences were within 0.01, the 60-item instruction-following test decided.

\section{Experiments}
\label{sec:deneyler}

\subsection{Evaluation Setup}
\label{sec:degerlendirme}

Cultural knowledge is measured with CulTURLU-Bench, our Turkish culture test: 1,000 four-option questions over eight domains (history, music, film and TV, general culture, literature, sports, cuisine, and folklore), each based on widely known topics in Türkiye. The test is given in a 5-shot setting: five questions with their answers, taken from a separate development set, precede each test question as earlier conversation turns. Instruction-tuned models receive the questions in their own chat template, and pretrained base models receive them as plain text; the log-probabilities of the answer letters are then compared.

General ability is measured with TurkishMMLU \cite{yuksel2024turkishmmlu} (5-shot) and the Turkish translation of MMLU \cite{hendrycks2021mmlu} (MMLU-TR, 4-shot from its development split), and with GSM8K \cite{cobbe2021gsm8k} (5-shot), ARC-Challenge \cite{clark2018arc} (25-shot), and HellaSwag \cite{zellers2019hellaswag} (10-shot) together with their Turkish translations, which use the same settings, all using lm-evaluation-harness \cite{gao2024lmeval}. For ARC and HellaSwag, length-normalized accuracy is reported. We used few-shot settings because, in zero-shot log-likelihood scoring without a chat template, some instruction-tuned models scored near chance level. Turkish language modeling is measured as token-level perplexity on 2,000 documents from the Turkish test split of FineWeb-2 \cite{penedo2025fineweb2}. Instruction following is measured with a 60-item test of programmatically verifiable instructions in the style of IFEval \cite{zhou2023instruction}; an item passes only if all of its conditions are met. On a 1,000-question test, the standard error of an accuracy around 0.6 is approximately 0.015.

\subsection{Main Results}
\label{sec:ana_sonuclar}

Table~\ref{tab:ana} compares the stages at each scale; for E2B, both the pretrained base model from which training started and the instruction-tuned model are shown. Culture training raised the culture score at all three scales, but at a cost: mathematics dropped most visibly at 4B, and instruction following weakened at 4B and 1B and remained low at E2B.

Skill recovery preserved the cultural gains at all three scales and substantially recovered mathematical performance. The 4B and 1B models approached or exceeded their original instruction-following performance, whereas E2B retained a larger instruction-following deficit relative to gemma-4-E2B-it. On the other general benchmarks, the final 4B and 1B models stayed close to their off-the-shelf versions, higher on some and slightly lower on others. The final E2B model, trained from the base model, remained below that model on MMLU-TR, English ARC, and HellaSwag.

Turkish language modeling also improved: on held-out FineWeb-2 test documents, the final models had far lower perplexity than the off-the-shelf instruction-tuned models at every scale. Because instruction tuning shifts a model away from plain-text continuation, chat models are expected to have higher perplexity on raw text than pretrained models; accordingly, the pretrained E2B base model had the lowest perplexity at its scale, and merging with the instruction-tuned model raised perplexity slightly above that of the CPT+SFT models.

\begin{table*}[t]
  \caption{Results of the training stages at three scales. base: pretrained model; -it: off-the-shelf instruction-tuned model; C+S: CPT+SFT model; final: final model. The best value at each scale is shown in bold; for perplexity ($\downarrow$), lower is better. E2B training started from the pretrained base model, so both the base model and the instruction-tuned model are shown for E2B. Instruction following is not applicable to the base model.}
  \label{tab:ana}
  \centering
  \small
  \setlength{\tabcolsep}{2.5pt}
  \begin{tabular}{>{\raggedright\arraybackslash}m{1.9cm}l *{10}{>{\centering\arraybackslash}p{0.8cm}}}
    \toprule
    & & \multicolumn{3}{c}{\textbf{Gemma~3 4B}} & \multicolumn{4}{c}{\textbf{Gemma~4 E2B}} & \multicolumn{3}{c}{\textbf{Gemma~3 1B}} \\
    & & \multicolumn{3}{c}{\footnotesize trained from -it} & \multicolumn{4}{c}{\footnotesize trained from base} & \multicolumn{3}{c}{\footnotesize trained from -it} \\
    \cmidrule(lr){3-5}\cmidrule(lr){6-9}\cmidrule(lr){10-12}
    Category & Benchmark & -it & C+S & final & base & -it & C+S & final & -it & C+S & final \\
    \midrule
    Culture & CulTURLU-Bench & 0.528 & 0.613 & \textbf{0.653} & 0.498 & 0.497 & 0.577 & \textbf{0.588} & 0.365 & \textbf{0.449} & 0.445 \\
    \midrule
    \multirow{2}{1.9cm}{\raggedright Turkish benchmarks} & TurkishMMLU & 0.432 & 0.354 & \textbf{0.446} & 0.421 & \textbf{0.449} & 0.382 & 0.413 & 0.247 & 0.231 & \textbf{0.259} \\
    & MMLU-TR & 0.475 & 0.409 & \textbf{0.482} & 0.455 & \textbf{0.458} & 0.401 & 0.419 & \textbf{0.336} & 0.303 & 0.331 \\
    \midrule
    Instruction following & Items passed (of 60) & 55 & 49 & \textbf{58} & -- & \textbf{57} & 37 & 47 & 45 & 34 & \textbf{47} \\
    \midrule
    \multirow{2}{1.9cm}{\raggedright Mathematics} & GSM8K & \textbf{0.759} & 0.580 & 0.750 & 0.232 & \textbf{0.537} & 0.380 & 0.529 & 0.255 & 0.197 & \textbf{0.265} \\
    & GSM8K-TR & \textbf{0.510} & 0.322 & 0.498 & 0.156 & \textbf{0.333} & 0.190 & 0.329 & \textbf{0.098} & 0.052 & 0.090 \\
    \midrule
    \multirow{4}{1.9cm}{\raggedright General reasoning} & ARC & \textbf{0.608} & 0.516 & 0.590 & \textbf{0.582} & 0.573 & 0.543 & 0.543 & 0.401 & 0.391 & \textbf{0.420} \\
    & ARC-TR & \textbf{0.494} & 0.417 & 0.468 & 0.440 & \textbf{0.487} & 0.406 & 0.451 & 0.311 & 0.316 & \textbf{0.328} \\
    & HellaSwag & 0.756 & 0.710 & \textbf{0.764} & \textbf{0.753} & 0.561 & 0.712 & 0.701 & 0.560 & 0.543 & \textbf{0.578} \\
    & HellaSwag-TR & 0.492 & 0.489 & \textbf{0.520} & \textbf{0.517} & 0.415 & 0.490 & 0.484 & 0.361 & 0.365 & \textbf{0.378} \\
    \midrule
    Turkish language modeling & Perplexity $\downarrow$ & 24.65 & \textbf{9.48} & 9.91 & \textbf{8.27} & 81.35 & 9.19 & 9.31 & 34.88 & \textbf{13.42} & 14.10 \\
    \bottomrule
  \end{tabular}
\end{table*}

\subsection{Skill Recovery at Each Scale}
\label{sec:odul_istismari}

The three recovery methods address the loss in different ways, and the best recipe depended on what each method could offer at a given scale.

\textbf{What each method contributes.} On-policy distillation gives a dense, token-level signal: the student writes its own answer, and the teacher scores every token of it. This works well when a teacher is clearly stronger on the target skill, but it also pulls the student toward the teacher's knowledge. Since the teachers were weaker than our models on Turkish culture, we applied distillation only to skills where the teacher was reliable (mathematics and instruction following). GRPO, in contrast, needs no teacher: the model learns from its own correct answers, rewarded by a programmatic check. This makes it suitable when no strong teacher is available, but it can only reinforce what the model can already sometimes do. For the same reason, reinforcement learning did not add cultural knowledge: if the model does not know the answer, none of its eight responses is correct and there is nothing to reward, and in all GRPO runs the culture scores stayed within noise. Merging requires no training; mixing the weights with the off-the-shelf instruction-tuned model brings back its instruction-following behavior, and the instruction share $\lambda$ controls how much cultural knowledge is given up in return.

\textbf{Training first, then merging.} The gains of training and merging add up. Applying distillation or GRPO first and merging afterward gave the highest mathematics scores at 4B and E2B, although at 4B the margin over merging alone was small (at most 0.015). Training improves the targeted skill beyond the CPT+SFT model, while merging restores the general behavior of the instruction-tuned model; since the two changes are largely complementary, the merged model keeps most of both.

\textbf{4B: distillation and merging.} At 4B, we distilled mathematics from two teachers. With Gemma~3 12B and pure distillation, the student quickly adopted the teacher's long step-by-step style; more of its answers were cut off at the length limit, and the run was stopped automatically after 19 rounds. With Gemma~4 31B, we combined distillation with the reward and a longer length limit. A loophole appeared in this run: the model collected rewards by solving Turkish math problems in English (after round 50, 94--98\% of its answers were in English). Adding a language gate to the reward closed it. Merging either distilled model with gemma-3-4b-it restored instruction following, and the selection rule chose the 12B-distilled model merged by SLERP. The final model exceeded the off-the-shelf model in instruction following and came close to it in mathematics. However, merging the CPT+SFT model directly with gemma-3-4b-it by SLERP, without distillation, gave nearly the same scores as the final model: at most 0.015 lower in mathematics and slightly higher on CulTURLU-Bench and HellaSwag. At 4B, most of the recovery therefore came from merging, and distillation added only a small gain in mathematics.

\textbf{E2B: GRPO under a tight merging budget.} E2B was trained from its pretrained base model rather than from the instruction-tuned version, so its CPT+SFT model was far behind gemma-4-E2B-it in instruction following (37 vs.\ 57 items). For the same reason, its weights are further from those of the instruction-tuned model, and merging was costly: instruction shares above 5\% quickly reduced cultural knowledge. Since merging alone could not close the gap, we relied first on GRPO, which improved mathematics from the model's own correct answers. Developing its reward exposed several forms of reward hacking \cite{casper2023open}. Repeated text earned the fluency reward, so fluency was rewarded only for correct answers. The model then learned to repeat the question, because dividing by the group standard deviation turned tiny reward differences into large gradients; this division was removed. After GRPO and merging ($\lambda=0.05$), instruction following was still low, so we applied distillation from gemma-4-E2B-it on instruction prompts, combined with a reward that checks the instructions programmatically. The teacher signal was needed here: with the checker reward alone, the model produced sentences that met the format but carried no meaning. In this stage, a meaningless answer in the Tamil script also received full reward because it met a word limit, and a foreign-script gate was added. Mixing the result half-and-half with the previous model raised instruction following from 43 to 47 items without lowering the other scores. We also tried merging only the later layers with the instruction-tuned model; this kept the CulTURLU-Bench score unchanged but broke free generation, a failure that multiple-choice scores did not reveal. None of the exploits above was visible on standard benchmarks either; each was found only by reading the generated answers.

\textbf{1B: merging alone.} At 1B, neither GRPO nor on-policy distillation gave a measurable gain over merging. The model's own answers were rarely good enough: GRPO found few correct answers to reinforce, and distillation applied together with merging stayed within one standard error of merging alone on every measure. We attribute this to the limited capacity of the 1B model. Merging with gemma-3-1b-it ($\lambda=0.4$) alone gave the best balance between culture and mathematics, and the simpler recipe was chosen.

\section{Discussion, Limitations, and Conclusion}
\label{sec:sonuc}

\textbf{Discussion.} One goal of this work was to release small models that are strong in Turkish and can run on local hardware. For this reason, we deliberately worked at the 1B--4B scale and compared our models with open models of similar size. At this scale, culture training brought our models above off-the-shelf models of the same size and, in several cases, above larger ones. The final 4B model (0.653) scores above every 1B--4B model in Table~\ref{tab:aile}; among the 9--12B models, it is above Gemma~2 9B (0.606) but below Bilge-9B (0.669), Gemma~3 12B (0.685), and Turkish-Gemma-9b-v0.1 (0.724). The final E2B model (0.588) scores above every 3--4B model in Table~\ref{tab:aile}, including the off-the-shelf Gemma~3 4B (0.528). Each final model scores above every off-the-shelf model of the same or smaller size in Table~\ref{tab:aile}. The final 1B model (0.445) also scores above larger models such as Qwen2.5 3B (0.423) and Phi-4-mini (0.406), and at the level of Llama~3.2 3B (0.441).

Some results were expected. Culture training increased cultural knowledge at every scale and weakened mathematics and instruction following, as reported in earlier work on catastrophic forgetting \cite{elhady2025emergent, li2024examining}. Two findings were particularly noteworthy. First, reinforcement learning did not add cultural knowledge. GRPO can only reward a correct answer that the model already produces, so it strengthens existing skills rather than teaching new facts. Second, no single recovery recipe was best at every scale. Training followed by merging worked best when a reliable training signal was available. At E2B, GRPO on the model's own correct answers followed by merging was clearly better than merging alone; at 4B, distillation from a stronger teacher followed by merging was best, but only slightly better than merging alone. At 1B, the model rarely produced good enough answers for either method, and merging alone was sufficient. At E2B, which was trained from the base model, merging was costly because its weights are further from those of the instruction-tuned model, and the final E2B model remained below its base model on MMLU-TR, ARC, and HellaSwag.

A practical lesson concerns evaluation. None of the reward exploits we found, and none of the broken free generation after layer-wise merging, was visible on multiple-choice benchmarks; each was found only by reading the generated answers. We therefore recommend reading model outputs at every step of skill recovery, not only tracking benchmark scores.

\textbf{Limitations.} The source entries of CulTURLU-Bench also appear in the training texts; the test therefore measures how much of the taught material was learned rather than generalization to unseen entities. Because candidates were selected among many settings using the same test sets, the final scores may be slightly optimistic. CulTURLU-Bench is multiple choice and scored by answer-letter probabilities, so it does not measure the quality of free-form answers. The instruction-following test is small: a difference of four items out of 60 is not meaningful on its own. All runs used a single seed. The dataset teaches cultural knowledge, such as facts about people, works, places, and practices, but not necessarily cultural values; knowing about a culture does not imply responding in line with its norms and values, which our evaluation does not measure. Skill recovery did not fully close the gap on every general benchmark: the final 4B and 1B models remain up to 0.03 below their off-the-shelf versions on some benchmarks, and the final E2B model remains below its base model on MMLU-TR, ARC, and HellaSwag, and below gemma-4-E2B-it on TurkishMMLU, MMLU-TR, ARC, and instruction following. Finally, all Turkish external benchmarks except TurkishMMLU are machine translations of English tests and may miss cultural and linguistic nuances.

\textbf{Conclusion.} Small language models can acquire substantial Turkish cultural knowledge while retaining most of their general capabilities. Model merging was central to skill recovery at all three scales, while the additional benefit of reinforcement learning and distillation varied across models. These findings suggest that source-grounded cultural adaptation, combined with selective skill recovery, offers a practical alternative to training language models from scratch. Future work should evaluate generalization to unseen entities, free-form cultural question answering, and robustness across training seeds.

\section*{Data and Model Availability}
\label{sec:erisim}
All datasets and models are available in the CulTURLU collection on Hugging Face: \url{https://huggingface.co/collections/ytu-ce-cosmos/culturlu}.
\begin{itemize}
  \item CulTURLU-Corpus: \url{https://huggingface.co/datasets/ytu-ce-cosmos/CulTURLU-Corpus}
  \item CulTURLU-Bench: \url{https://huggingface.co/datasets/ytu-ce-cosmos/CulTURLU-Bench}
  \item CulTURLU-Gemma3-4B: \url{https://huggingface.co/ytu-ce-cosmos/CulTURLU-Gemma3-4B}
  \item CulTURLU-Gemma4-E2B: \url{https://huggingface.co/ytu-ce-cosmos/CulTURLU-Gemma4-E2B}
  \item CulTURLU-Gemma3-1B: \url{https://huggingface.co/ytu-ce-cosmos/CulTURLU-Gemma3-1B}
\end{itemize}

\section*{Acknowledgments}
This work was supported by the Gemma Academic Program, which provided Google Cloud credits.

The numerical calculations reported in this paper were fully performed using the EuroHPC Joint Undertaking (EuroHPC JU) supercomputer MareNostrum 5, hosted by the Barcelona Supercomputing Center (BSC). Access to MareNostrum 5 was provided through a national access call coordinated by the Scientific and Technological Research Council of Türkiye (TÜBİTAK). We gratefully acknowledge BSC, TÜBİTAK, and the EuroHPC JU for providing access to these resources and supporting this research.

%Bibliography
\bibliographystyle{unsrt}  
\bibliography{references}

\end{document}